\documentclass[twoside]{article}

\usepackage{natbib}
\usepackage{style}
\newtheorem{theorem}{Theorem}

\usepackage{amsmath,amsfonts,bm}

\def\eqref#1{equation~\ref{#1}}

\def\1{\bm{1}}

\def\eps{{\epsilon}}

\DeclareMathAlphabet{\mathsfit}{\encodingdefault}{\sfdefault}{m}{sl}
\SetMathAlphabet{\mathsfit}{bold}{\encodingdefault}{\sfdefault}{bx}{n}

\DeclareMathOperator{\Tr}{Tr}

\usepackage{graphicx}
\usepackage{hyperref}
\usepackage{url}
\usepackage{booktabs}
\usepackage{longtable}
\usepackage{multirow}
\usepackage[preprint]{aistats2027}
\begin{document}

%

%

\twocolumn[

\aistatstitle{Revisiting Doob's Lagrangian for Underdamped Langevin Dynamics}

\aistatsauthor{ Trung Nguyen \And Chandrajit Bajaj }

\aistatsaddress{ The University of Texas at Austin \And The University of Texas at Austin } ]

\begin{abstract}
    The Transition Path Sampling (TPS) problem in computational chemistry asks for the most probable transition paths between two molecular conformations.~\citet{du2024doob} show that TPS is equivalent to a variational problem that can be solved approximately and efficiently using a Gaussian parameterization. However, under underdamped Langevin dynamics (ULD), their parameterization violates both the kinematic constraint (velocities equal the derivatives of positions) and the boundary constraints (transition paths start and end at given conformations). These violations, in turn, might affect the quality of the output paths. Building on~\citet{du2024doob}'s construction, we develop a parameterization that retains efficiency and respects constraints. Our key innovations are necessary and sufficient conditions for a parameterization to be a feasible candidate solution of the variational problem. For practitioners, our construction eliminates the need to choose two hyperparameters: the covariance floor and the artificial spatial diffusion coefficient. Our construction generalizes to mixture-of-Gaussian approximations. Numerical examples agree with the theory and demonstrate improvements of the new construction.
\end{abstract}
\section{Introduction}
This paper is about Transition Path Sampling (TPS) under Underdamped Langevin Dynamics (ULD). We illustrate TPS using the protein folding process. A protein first forms in its primary structure, which is one or more linear chains of amino acids. To function, it must fold into its three-dimensional structure (tertiary or quaternary, depending on the protein). Given both the primary structure and the functional structure of a protein, we are interested in its folding pathways. A popular model for the physics governing the motion of atoms in molecules, in general, and proteins, in particular, is Underdamped Langevin Dynamics (ULD). For a protein with $N$ atoms, each atom has three coordinates; we can represent the protein by a $3N$-dimensional vector $X$. We similarly collect the velocities of all atoms into a vector $V$. ULD describes how the pair $(X,V)$ evolves over time. The configuration $X$ moves according to the current velocity $V$, while the velocity is continuously modified by three effects: the molecular energy landscape represented by a scalar potential function $\calU$; dissipation; and random perturbations from the surrounding environment. ULD takes the form
\begin{equation*}
    \begin{aligned}
    &\df X_t = V_t\,\df t,\\    
    &\df V_t = \left(-M^{-1}\nabla\calU(X_t)-\gamma V_t\right)\df t+\sqrt{\lambda}\,M^{-1/2}\df W_t.
    \end{aligned}
\end{equation*}
where $M$ is the diagonal mass matrix whose diagonal entries are equal to the masses of atoms at the corresponding positions, $\gamma$ is a positive damping coefficient, and the constant $\lambda>0$ comes from conservation of energy~\citep{neumaier1997molecular}.\\
The traditional approach to TPS is Markov Chain Monte Carlo on path spaces~\citep{bolhuis2021transition}, which guarantees unbiased sampling but is computationally expensive. However, with the success of neural networks and gradient-based optimization in solving sampling problems in other domains such as image and text, there is growing interest in applying those tools to Transition Path Sampling~\citep{du2024doob,tps-om,jing2022torsional}. Our work builds on~\citep{du2024doob}, which frames TPS as a variational problem and solves it approximately and efficiently using neural network parameterization. However, their parameterization violates the ULD kinematic constraint and the two-endpoint conditions. Thus, we propose a new parameterization that respects constraints and retains efficiency.\\
We begin by providing background and motivation in Section~\ref{sec:background_motivation}. Section~\ref{sec:proposed_parameterization} presents our proposed parameterization. Numerical examples and their analysis are given in Section~\ref{sec:experiments}. All proofs are given in Appendix~\ref{sec:app_proof}.

\section{Background and Motivation}
\label{sec:background_motivation}

\subsection{Notations}
Let
\begin{equation*}
    \begin{aligned}
    C^k(\calX;\calY)
    :=
    \{&f:\calX\to \calY\mid\\
      &f \text{ is \(k\)-times continuously differentiable}
    \}.        
    \end{aligned}
\end{equation*}
When \(\calY=\mathbb{R}\), write \(C^k(\calX):=C^k(\calX;\mathbb{R})\).

For a vector field \(\mathcal G\),
\[
    \mathcal{G}
    =
    \left(
        \mathcal{G}_1,\ldots,\mathcal{G}_d
    \right):
    \mathbb{R}_x^d
    \times
    \mathbb{R}_v^d
    \times
    [0,T]
    \longrightarrow
    \mathbb{R}^d,
\]
If \(\calG\) is differentiable with respect to $v$,
its divergence with respect to \(v\) is
\[
    \nabla_v\cdot\mathcal{G}(x,v,t)
    \defeq
    \sum_{i=1}^d
    \partial_{v_i}\mathcal{G}_i(x,v,t).
\]
Similar for $x$,
\[
    \nabla_x\cdot\mathcal{G}(x,v,t)
    \defeq
    \sum_{i=1}^d
    \partial_{x_i}\mathcal{G}_i(x,v,t).
\]
$\bbO_k,\bbI_k$ denotes $k-$by-$k$ all-zero and identity matrices, respectively.\\
All displayed block matrices are partitioned according to
\[
    \mathbb{R}^{2d}
    =
    \mathbb{R}_x^d
    \times
    \mathbb{R}_v^d.
\]

$\rm{p}_{(\mathbf{\cdot})}\left(z^{(2)},t_2\mid\,z^{(1)},t_1\right)$, where $(\mathbf{\cdot})$ is the name of one of our dynamics, denotes the transition density from point $z^{(1)}$ at time $t_1$ to point $z^{(2)}$ at time $t_2$ under the corresponding dynamics.

Fix a positive integer $d$ and a time horizon $T>0$. Let $W,\,\Tilde{W}$ be standard
$d$ and $2d$ dimensional Brownian motions, respectively. Fix $x_0,v_0,x_T,v_T\in\bbR^d$, a constant $\gamma>0$, a constant $\lambda>0$, and a
positive-definite diagonal mass matrix
\[
  M=\diag(m_1,\ldots,m_d),
  \qquad m_i>0.
\]

Let $z_0=(x_0,v_0),\,z_T=(x_T,v_T)$. Throughout the paper, we use $z$ to indicate a $2d$-dimensional vector, and use $z=\begin{bmatrix}
    x\\v
\end{bmatrix}$ interchangeably where $x,v$ are $d-$dimensional vectors.

Denote the potential function by $\calU\colon\bbR^d\to\bbR$.

Consider the underdamped Langevin dynamics (ULD)
\begin{equation}
  \label{eq:uld}
  \tag{ULD}
  \begin{aligned}
    \df X_t &= V_t\,\df t,\\
    \df V_t
      &= \left(-M^{-1}\nabla\calU(X_t)-\gamma V_t\right)\df t
         +\sqrt{\lambda}\,M^{-1/2}\df W_t.
  \end{aligned}
\end{equation}
Define the phase-space drift
\[
  b\colon\bbR^{2d}\to\bbR^{2d},\quad b(x,v)=[v,\,-M^{-1}\nabla\calU(x)-\gamma v]^\top.
\]
and the matrix
\[
  \Xi\in\bbR^{2d\times2d},\quad \Xi=\begin{bmatrix}
      \bbO_d&\bbO_d\\
      \bbO_d&\sqrt{\lambda}M^{-1/2}
  \end{bmatrix}.
\]
We use $b_x(x,v)\defeq\,v$ and $b_v(x,v)\defeq-M^{-1}\nabla\calU(x)-\gamma\,v$ to denote the first and second components of $b(x,v)$.\\
Let $Z=(X,V)$. The~\refeq{eq:uld} can be written as
\begin{equation}
    \label{eq:uld_compact}
    \df\,Z_t=b(Z_t)\df\,t+\Xi\df\,\Tilde{W}_t
\end{equation}

In Transition Path Sampling (TPS), we couple Equation~\refeq{eq:uld_compact} with boundary conditions (BCs), namely
\begin{equation}
    \label{eq:BCs}
    Z_0=z_0,\,\quad\,Z_T=z_T.
\end{equation}
In the remainder, we will use the term~\refeq{eq:TPS} to refer to the coupling of Equation~\refeq{eq:uld_compact} with BCs~\ref{eq:BCs}. In other words,
\begin{align*}
    \label{eq:TPS}
    \df\,Z_t&=b(Z_t)\df\,t+\Xi\df\,\Tilde{W}_t,\tag{TPS}\\
    Z_0&=z_0,\,\quad\,Z_T=z_T.
\end{align*}

The Related Work section provides further background on TPS, including different approaches.

\subsection{Background}
This paper follows the approach taken by \citet{du2024doob}. In brief, the approach has two steps. First, we eliminate the condition on $Z_T$ by transforming TPS into an equivalent form named~\refeq{eq:TPS-1BC}:
\begin{align*}
    \label{eq:TPS-1BC}
    \df\,Z_t&=\Tilde{b}(Z_t,t)\df\,t+\Xi\df\,\Tilde{W}_t,\tag{TPS-1BC}\\
    Z_0&=z_0.
\end{align*}
As seen, \refeq{eq:TPS-1BC} replaces the drift $b$ with a time-dependent drift $\Tilde{b}$. Second, we form a variational formulation such that solving the variational problem gives solutions to~\refeq{eq:TPS-1BC}.\\
Next, we detail each step. The first step makes use of Doob's $h-$transform as follows. Define our reference dynamics,~\refeq{eq:REF}, as
\begin{align*}
    \label{eq:REF}\df\,\Tilde{Z}_t&=b(\Tilde{Z}_t)\df\,t+\Xi\df\Tilde{W}_t,\tag{REF}\\
    \Tilde{Z}_0&=z_0.
\end{align*}
Let
\[
h\colon\bbR^{2d}\times(0,T)\to\bbR,\quad\,h(z,t)\defeq\,\rm{p}_{(\refeq{eq:REF})}\left(z_T,T\mid\,z,t\right).
\]
and
\begin{equation}
    \begin{aligned}
    &r\colon\bbR^{2d}\times(0,T)\to\bbR^d,\\
    &r(x,v,t)\defeq\nabla_v\log h(x,v,t).
    \end{aligned}
\end{equation}
Then~\refeq{eq:TPS} is equivalent to~\refeq{eq:TPS-1BC} whose $\Tilde{b}$ is given by~\citep[Theorem 7.11, page 115]{sarkka2019applied}:
\begin{equation}
    \label{eq:tilde_b}
    \begin{aligned}
    &\Tilde{b}\colon\bbR^{2d}\times(0,T)\to\bbR^{2d},\\
    &\Tilde{b}(x,v,t)\defeq\,b(x,v)+\left[0,\,\lambda\,M^{-1}r(x,v,t)\right]^\top.
    \end{aligned}
\end{equation}
We use $\Tilde{b}_x(x,v,t)\defeq\,v$ and $\Tilde{b}_v(x,v,t)\defeq\,b_v(x,v)+\lambda\,M^{-1}r(x,v,t)$ to denote the first and second components of $\Tilde{b}(x,v,t)$.
Note that $\nabla_v$ means gradients taken with respect to $v$ only.\\
For the second step, let
\begin{equation}
    \label{eq:marginal_density}
    \rho\colon\bbR^{2d}\times(0,T)\to\bbR,\quad\,\rho(\cdot,t)\defeq\rm{p}_{(\refeq{eq:TPS-1BC})}\left(\cdot,t\mid\,z_0,0\right).
\end{equation}
Thus, $\rho$ satisfies the Fokker--Plack (FP) equation for~\ref{eq:TPS-1BC}:
\begin{equation}
    \label{eq:FP}
    \partial_t\rho=-\nabla_x\cdot\left(\Tilde{b}_x\,\rho\right)-\nabla_v\cdot\left(\Tilde{b}_v\,\rho\right)+\frac{\lambda}{2}\sum_{i=1}^d\frac{\partial_{v_i,v_i}\rho}{m_i}.\tag{FP}
\end{equation}

\begin{theorem}[Variational formulation for TPS]
    \label{thm:variational}
    The pair $\left(\rho,r\right)$ is the unique minimizer of the Lagrangian action functional
    \begin{equation}
        \label{eq:variational}
        \calS(\Tilde{\rho},\Tilde{r})=\lambda\,\int_0^T\df t\int\df z\,\left[\Tilde{r}(z,t)^\top\,M^{-1}\Tilde{r}(z,t)\Tilde{\rho}(z,t)\right],
    \end{equation}
    assuming $\calS(\rho,r)<\infty$,
    
    subject to $\forall\,0<t<T,$
    \begin{align}
        &\label{eq:drift_x_constraint}\Tilde{\Tilde{b}}_x=v,\\
        &\label{eq:fp_constraint}\partial_t\Tilde{\rho}=-\nabla_x\cdot\left(\Tilde{\Tilde{b}}_x\,\Tilde{\rho}\right)-\nabla_v\cdot\left(\Tilde{\Tilde{b}}_v\,\Tilde\rho\right)+\frac{\lambda}{2}\sum_{i=1}^d\frac{\partial_{v_i,v_i}\Tilde\rho}{m_i}\\
        &\label{eq:bound_constraint}\Tilde\rho(z,0)=\delta(z-z_0),\quad\Tilde\rho(z,T)=\delta(z-z_T),\\
        &\label{eq:drift_v_constraint}\Tilde{r}=\frac{M}{\lambda}\left(\Tilde{\Tilde{b}}_v-b_v\right).
    \end{align}
\end{theorem}

\subsection{Motivation}
\label{sec:motivation}

Theorem~\ref{thm:variational} is similar to \citep[Theorem 1]{du2024doob}, however, we modify \citep[Theorem 1]{du2024doob} because the matrix $\Xi$ is singular. It is worth mentioning that to handle the second-order dynamics, \citet{du2024doob} adds a positive spatial diffusion coefficient $\xi$ to the~\ref{eq:uld}, so that it becomes
\begin{equation}
\label{modified_uld}\tag{modified ULD}
  \begin{aligned}
    \df X_t &= V_t\,\df t+{\xi}\df W_t,\\
    \df V_t
      &= \left(-M^{-1}\nabla\calU(X_t)-\gamma V_t\right)\df t
         +\sqrt{\lambda}\,M^{-1/2}\df W_t.
  \end{aligned}
\end{equation}

To solve the variational problem, \citet{du2024doob} parameterize
\begin{align}
    \label{eq:tilde_rho}
    \Tilde\rho_\theta(z,t)&=\calN\left(z\mid\mu_{\theta}(t),\Sigma_{\theta}(t)\right),\\
    \label{eq:tilde_tilde_b}
    \Tilde{\Tilde{b}}^{(0)}_\theta(z,t)&=\dot{\mu}_{\theta}(t)+\frac12\left[\dot{\Sigma}_\theta(t)-\Xi\Xi^\top\right]\Sigma_\theta^{-1}(t)(z-\mu_{\theta}(t)),
\end{align}
and optimizes over $\theta\in\Theta$.

$\mu_\theta$ and $\Sigma_\theta$ are parameterized using neural networks:
\begin{equation}
    \begin{aligned}
        \label{eq:du_para_mu_sig}
        \mu_\theta(t)&=\left(1-\frac{t}{T}\right)z_0+\frac{t}{T}z_T+\frac{t}{T}\left(1-\frac{t}{T}\right)\mathrm{NNET}_\mu(t,z_0,z_T),\\
        \Sigma_\theta(t)&=\frac{t}{T}\left(1-\frac{t}{T}\right)\rm{diag}\left(\mathrm{NNET}_\Sigma(t,z_0,z_T)\right)+\sigma^2_{\rm{min}}\bbI_{2d}.
    \end{aligned}
\end{equation}
where $\rm{diag}$ denotes a diagonal matrix.
Transition paths are then obtained by integrating
\begin{equation}
    \label{eq:du-comp-dynamics}
    \begin{aligned}
        \df\,Z_t&=\Tilde{\Tilde{b}}^{(0)}_{\theta}(Z_t,t)\df\,t+\Xi\df\Tilde{W}_t,\\
        Z_0&=z_0.        
    \end{aligned}
\end{equation}
Note that $\Tilde{\rho}_\theta$ and $\Tilde{\Tilde{b}}^{(0)}_\theta$ given by Equations~\refeq{eq:tilde_rho},~\refeq{eq:tilde_tilde_b} satisfy the constraint~\refeq{eq:fp_constraint} of Theorem~\ref{thm:variational}~\citep[Prop.3]{du2024doob}. However, in general,
Equation~\refeq{eq:tilde_tilde_b} gives $\Tilde{\Tilde{b}}_x(z,t)\not\equiv v$, which violates Constraint~\refeq{eq:drift_x_constraint}, which states the physical law that velocities are derivatives of positions.\\
Furthermore, Equation~\refeq{eq:du_para_mu_sig} gives $\Sigma_\theta(0)=\Sigma_\theta(T)=\sigma_{\rm{min}}^2\bbI_{2d}$, which violates Constraint~\refeq{eq:bound_constraint}.
\paragraph{Connecting constraint~\refeq{eq:drift_x_constraint} to path quality measurement}
In practice, path quality is measured using path log-likelihood under discrete versions of~\refeq{eq:uld}~\citep{du2024doob} since using the continuous one requires solving the Fokker--Planck PDE of transition densities~\citep[pages 68-69]{sarkka2019applied}. The following lemma gives likelihood formulations for Euler-Maruyama (EU) discretizations.
\begin{lem}[Path log-likelihood under EU discretizations]
    \label{lem:log-likelihood}
    Fix the initial state $(x_0,v_0)$. Given an arbitrary small but fixed time step $\Delta_t$, suppose that we use the Euler-Maruyama (EU) algorithm to discretize the~\refeq{eq:uld} on the time grid $\{i\Delta_t\}_{i=0}^n$. Thus, the likelihood of any path $P=\{(x_0,v_0),(x_1,v_1),(x_2,v_2),\ldots,(x_n,v_n)\}$ under the discretization is \textbf{non-zero} \textit{if and only if} for all $0\leq\,i\leq\,n-1,\,x_{i+1}=x_i+v_i\Delta_t$. Provided the condition is satisfied, the path log-likelihood is given by
    \begin{equation}
    \label{eq:path_log_likelihood_form}
        \sum_{i=0}^{n-1}\left[\frac12\log\det(M)-\frac{d}{2}\log(2\pi\lambda\Delta_t)-\frac{\Delta_{v,i}^\top\,M\Delta_{v,i}}{2\lambda\Delta_t}\right]
    \end{equation}
    where $\Delta_{v,i}=v_{i+1}-v_i+\Delta_t\left(M^{-1}\nabla\calU(x_i)+\gamma\,v_i\right)$ for all $0\leq\,i\leq\,n-1$.
\end{lem}

A consequence of Lemma~\ref{lem:log-likelihood} is that if one uses the EU method to solve the dynamics~\refeq{eq:du-comp-dynamics}, and then measures the path log-likelihood under EU discretizations of the~\ref{eq:uld}, since $\Delta_t$ is arbitrary, the necessary and sufficient condition to have a non-zero path likelihood is that $\Tilde{\Tilde{b}}_x\equiv\,v$.

Since~\citet{du2024doob} measured under discretizations of~\ref {modified_uld}, note that as the spatial diffusion coefficient approaches 0, the dynamics recover the ULD, and the transition-path log-likelihood approaches $-\infty$.

\begin{remark}[Connecting~\ref{eq:path_log_likelihood_form} to~~\ref{eq:variational}]
    In~\ref{eq:path_log_likelihood_form}, if we have that $v_{i+1} - v_{i}=\Delta_t\,\Tilde{\Tilde{b}}_v(x_i,v_i,t_i)$, then $\Delta_{v,i}$ can be expressed as $\Delta_{v,i}=\Delta_t\left(\Tilde{\Tilde{b}}_{v,i} - b_{v,i}\right)=\lambda\,M^{-1}\Tilde{r}_i$ where $\Tilde{\Tilde{b}}_{v,i}\defeq\Tilde{\Tilde{b}}_v(x_i,v_i,t_i)$, $b_{v,i}=b_v(x_i,v_i)=-M^{-1}\nabla\calU(x_i)-\gamma\,v_i$, and $\Tilde{r}$ given by~\ref{eq:drift_v_constraint}. Hence, maximizing path log-likelihood in~\ref{eq:path_log_likelihood_form} is equivalent to minimizing 
    \[
    \sum_{i=0}^{n-1}\Tilde{r}_i^\top\,M^{-1}\Tilde{r}_i,
    \]
    which is a discrete version of~\ref{eq:variational}.
\end{remark}

\section{Proposed parameterization}
\label{sec:proposed_parameterization}
\subsection{Drift construction}
We aim to restore Constraint~\refeq{eq:drift_x_constraint} for the drift $\Tilde{\Tilde{b}}$ in the Doob-Lagrangian framework. Our strategy is to start from the formula~\refeq{eq:tilde_tilde_b}, and work towards a $\Tilde{\Tilde{b}}$ satisfying~\refeq{eq:drift_x_constraint}.\\
Given a candidate density $\Tilde{\rho}$, we say a drift $\Tilde{\Tilde{b}}$ realizes $\Tilde{\rho}$ if $\Tilde{\rho}$ and $\Tilde{\Tilde{b}}$ satisfy Equation~\refeq{eq:fp_constraint}.
\begin{lem}[Structure of density-realizing drifts]
    \label{lem:w}
    Given a candidate density $\Tilde{\rho}$ and one drift $\Tilde{\Tilde{b}}^{(0)}$ realizing $\Tilde{\rho}$, every drift realizing $\Tilde{\rho}$ is of the form
    \[
    \Tilde{\Tilde{b}}=\Tilde{\Tilde{b}}^{(0)}+w
    \]
    where $w\colon\bbR^{2d}\times(0,T)\to\bbR^{2d}$ satisfies the weighted divergence-free equation $\nabla\cdot(\Tilde{\rho}\,w)=0$ for all $z\in\bbR^{2d},\,t\in(0,T)$.
\end{lem}
Using Lemma~\ref{lem:w}, for $\Tilde{\Tilde{b}}$ realizing $\Tilde{\rho}$ and satisfying its $x-$component $\Tilde{\Tilde{b}}_x\equiv\,v$, the \textit{necessary and sufficient condition} is
    \begin{equation}
        \begin{aligned}
            \label{eq:nece_suff_w}
            \nabla\cdot(\Tilde\rho w)&=0,\\ 
            \Tilde{\Tilde{b}}^{(0)}_x+w_x&=v.
        \end{aligned}
    \end{equation}
\begin{lem}[Gaussian-weighted divergence-free]
    \label{lem:gau_div_free}
    Let $g\colon\bbR^{n}\to(0,\infty),\quad g(z)=\calN(z\mid0,P)=\frac{\exp(-z^\top P^{-1}z/2)}{(2\pi)^d\det(P)^{1/2}}$ be a centered Gaussian density with covariance matrix $P$. Let $\beta\in\bbR^{n\times n}$ be a skew-symmetric matrix, i.e., $\beta=-\beta^\top$. Let $\omega\colon\bbR^{n}\to\bbR^{n},\quad\omega(z)=\beta\,P^{-1}z$. Then $\nabla\cdot(g\omega)=0.$
\end{lem}
\medskip
\begin{lem}[Kinematic identities of moments]
    \label{lem:kin}
    Let $\Tilde{\Xi}_{xx},\Tilde{\Xi}_{xv},\Tilde{\Xi}_{vv}$ map $\bbR^{2d}\times[0,T]$ to $\bbR^{d\times\,d}$. Denote the matrix diffusion $\Tilde{\Xi}\colon\bbR^{2d}\times[0,T]\to\bbR^{2d\times\,2d},$
    \[
    \Tilde{\Xi}(z,t)=\begin{bmatrix}
    \Tilde{\Xi}_{xx}(z,t)&\Tilde{\Xi}_{xv}(z,t)\\
    0_d&\Tilde{\Xi}_{vv}(z,t)
  \end{bmatrix}.
    \]
    Consider the SDE
\begin{equation}
  \label{eq:lem_kin}
  \df Z_t=\Tilde{\Tilde{b}}(Z_t,t)\df t+\Tilde{\Xi}(Z_t,t)\df\tilde{W}_t.
\end{equation}

For $0\leq\,s\leq\,t\leq\,T$, and $z\in\bbR^{2d}$, let 
\begin{equation}
    \begin{aligned}
        \mu_x(t,s,z)&=\bbE\,[X_t\mid\,Z_s=z],\\
        \mu_v(t,s,z)&=\bbE\,[V_t\mid\,Z_s=z],\\
        \Sigma_{xx}(t,s,z)&=\bbE[(X_t-\mu_x(t,s,z))(X_t-\mu_x(t,s,z))^\top\mid\,Z_s=z],\\
        \Sigma_{xv}(t,s,z)&=\mathbb E[(X_t-\mu_x(t,s,z))(V_t-\mu_v(t,s,z))^\top\mid\,Z_s=z],
    \end{aligned}
\end{equation}
and $\Sigma_{vx}(t,s,z)=\Sigma_{xv}^\top(t,s,z)$.

The following two statements are equivalent.
\begin{itemize}
    \item[1)]For $0\leq\,t<T,$\begin{equation}
        \Tilde{\Tilde{b}}_x(z,t)\equiv v,\quad
        \Tilde{\Xi}_{xx}\equiv\,\Tilde{\Xi}_{xv}\equiv0_d.
    \end{equation}
    \item[2)] For every $0\leq\,s<T$ and every deterministic state $Z_s=z$, the following moment identities hold for $s\leq t<T$,
    with right derivatives at $t=s$:
    \begin{equation}
        \begin{aligned}
        &\frac{\partial\mu_x}{\partial\,t}(t,s,z) = \mu_v(t,s,z),\\
        &\frac{\partial\Sigma_{xx}}{\partial\,t}(t,s,z)=\Sigma_{xv}(t,s,z)+\Sigma_{vx}(t,s,z).
        \end{aligned}
    \end{equation}
\end{itemize}
\end{lem}
\medskip
Lemma~\ref{lem:kin} might be of independent interest. For the remainder of the paper, we run the dynamics starting from $z_0$ at time $0$. Thus, for simplicity of notation, we omit $s$ and $z$, and write $\mu(t),\Sigma(t),\dot\mu(t),\dot\Sigma(t)$ as short-hands for $\mu(t,0,z_0),\Sigma(t,0,z_0),\frac{\partial\mu}{\partial\,t}(t,0,z_0),\frac{\partial\Sigma}{\partial\,t}(t,0,z_0)$. Hence, for all $0\leq\,t<T$,
\begin{equation}\label{eq:kin}
    \dot\mu_x(t)=\mu_v(t),\quad\dot\Sigma_{xx}(t)=\Sigma_{xv}(t)+\Sigma_{vx}(t).
\end{equation}
\begin{lem}[Skew-symmetry]
    \label{lem:B_form}
    Let $\mu_x,\mu_v$ map $[0,T]$ to $\bbR^d$, and $\Sigma_{xx},\Sigma_{xv},\Sigma_{vx},\Sigma_{vv}$ map $[0,T]$ to $\bbR^{d\times\,d}$ satisfy Identities~\refeq{eq:kin}. In addition, $\Sigma_{xx}(t),\Sigma_{vv}(t)$ are symmetric, and $\Sigma_{xv}(t)=\Sigma_{vx}^\top(t)$ for all $t\in[0,T]$.\\
    Let $B_{xx},B_{xv}, B_{vx}$ map $[0,T]$ to $\bbR^{d\times\,d}$ as follows.
    \begin{equation}
      \begin{aligned}
        B_{xx}(t)&=\Sigma_{vx}(t)-\frac12\dot\Sigma_{xx}(t),\\
        B_{xv}(t)&=\Sigma_{vv}(t)-\frac12\dot\Sigma_{xv}(t),\\
        B_{vx}(t)&=-B_{xv}(t)^\top.
      \end{aligned}
      \label{eq:omega}
    \end{equation}
    Let $B_{vv}\colon[0,T]\to\bbR^{d\times\,d}$ such that $B_{vv}(t)$ is skew-symmetric for all $t$.\\
    Then $B(t)$ is skew-symmetric for all $t\in[0,T]$, where
    \begin{equation}
        B(t)=\begin{bmatrix}
            B_{xx}(t)&B_{xv}(t)\\B_{vx}(t)&B_{vv}(t)
        \end{bmatrix}.
    \end{equation}
\end{lem}
\medskip
\begin{theorem}[Drift construction]
    \label{thm:drift_construction}
    Let $\Tilde{\rho}(\cdot,t)=\calN(\cdot\mid\mu_t,\Sigma_t)$ where $\mu,\Sigma$ satisfy Identities~\refeq{eq:kin}. 
    
    Let $\Tilde{\Tilde{b}}^{(0)}\colon\bbR^{2d}\times(0,T)\to\bbR^{2d}$ be $\Tilde{\Tilde{b}}^{(0)}(z,t)=\dot{\mu}_t+\frac12\left[\dot{\Sigma}_t-\Xi\Xi^\top\right]\Sigma_t^{-1}(z-\mu_t).$ 
    
    Let $B\colon[0,T]\to\bbR^{2d}$ be defined as in Lemma~\ref{lem:B_form}, and let $w\colon\bbR^{2d}\times(0,T)\to\bbR^{2d},\quad w(z,t)=B_t\Sigma^{-1}_t\left(z-\mu_t\right)$.

    Then, $\Tilde{\rho},\Tilde{\Tilde{b}}^{(0)},$ and $w$ satisfy Identities~\refeq{eq:nece_suff_w} for $t\in(0,T)$.
    Thus, our drift construction is $\Tilde{\Tilde{b}}=\Tilde{\Tilde{b}}^{(0)}+w$, which is given by
    \begin{equation}
        \label{explicit_form_new_construction}
        \begin{bmatrix}
            v\\
            \dot\mu_v + S\Sigma^{-1}(z-\mu)
        \end{bmatrix}
    \end{equation}
where $S\defeq\begin{bmatrix}
                \dot\Sigma_{vx}-\Sigma_{vv}&\frac12\dot\Sigma_{vv}-\frac12\lambda\,M^{-1}+B_{vv}
            \end{bmatrix}$ denotes the $d$-by-$2d$ matrix containing two $d$-by-$d$ block matrices: $\dot\Sigma_{vx}-\Sigma_{vv}$ and $\frac12\dot\Sigma_{vv}-\frac12\lambda\,M^{-1}+B_{vv}$.
\end{theorem}
\begin{remark}
    Using~\ref{explicit_form_new_construction} keeps the number of force evaluations the same as using $\Tilde{\Tilde{b}}^{(0)}$. 
\end{remark}
\begin{remark}
    At $t=0$ and $t=T$, $\Tilde{\Tilde{b}}(z_0,0)=\dot\mu(0)=(v_0,\dot\mu_v(0))$ and $\Tilde{\Tilde{b}}(z_T,T)=\dot\mu(T)$ following~\citep[equation (5.50), page 70]{sarkka2019applied}.
\end{remark}
\begin{remark}[Generalizing to Gaussian Mixture] For $k=1,\ldots,\rm{K}$, let $\Tilde{\rho}^{(k)}$ be candidate densities, $\rm{wei}^{(k)}$ be mixture weights, and let $\Tilde{\Tilde{b}}^{(k)}$ realize $\Tilde{\rho}^{(k)}$ whose $\Tilde{\Tilde{b}}^{(k)}_x\equiv\,v$. Let $\Tilde{\rho}^{(\rm{mix})}=\sum_k\rm{wei}^{(k)}\Tilde{\rho}^{(k)}$. Let
\begin{equation}
    \Tilde{\Tilde{b}}^{(\rm{mix})}=\sum_k\frac{\rm{wei}^{(k)}\Tilde{\rho}^{(k)}}{\Tilde{\rho}^{(\rm{mix})}}\Tilde{\Tilde{b}}^{(k)}.
\end{equation}
    By~\citep[Prop.4]{du2024doob}, $\Tilde{\Tilde{b}}^{(\rm{mix})}$ realizes $\Tilde{\rho}^{(\rm{mix})}$. In addition, $\Tilde{\Tilde{b}}^{(\rm{mix})}_x\equiv\,v$ since $\sum_k\frac{\rm{wei}^{(k)}\Tilde{\rho}^{(k)}}{\Tilde{\rho}^{(\rm{mix})}}\equiv1$.
\end{remark}
\medskip
\subsection{Moment Parameterizations}
\label{sec:new_param}
Recall from Section~\ref{sec:motivation} that parameterizations of $\Tilde{\rho}$ by Equations~\refeq{eq:du_para_mu_sig} violate Constraint~\refeq{eq:bound_constraint}. In this section, we give a parameterization that satisfies Identities~\refeq{eq:kin} and Constraint~\refeq{eq:bound_constraint}. 
\paragraph{Mean construction} Let
\begin{equation}
    \begin{aligned}
        \label{eq:impl_mu_x}
        \mu_x(t)&=\left(1-\frac{t}{T}\right)x_0+\frac{t}{T}x_T+\frac{t}{T}\left(1-\frac{t}{T}\right)\bfm(t).        
    \end{aligned}
\end{equation}
where $\bfm\colon[0,T]\to\bbR^d$.
Since $\mu_v=\dot{\mu}_x$, we obtain
\begin{equation}
    \label{eq:impl_mu_v}
    \mu_v(t)=\frac{x_T-x_0}{T}+\frac{T-2t}{T^2}\bfm(t)+\frac{t}{T}\left(1-\frac{t}{T}\right)\dot{\bfm}(t).
\end{equation}
Given that $\mu_v(0)=v_0$ and $\mu_v(T)=v_T$, we obtain
\begin{equation}
    \begin{aligned}
        \bfm(0)&=\bfm_0=x_0+Tv_0-x_T,\\
        \bfm(T)&=\bfm_T=x_T-Tv_T-x_0.
    \end{aligned}
\end{equation}
Finally, we parameterize $\bfm$ using a neural network, that is,
\begin{equation}
    \bfm(t)=\left(1-\frac{t}{T}\right)\bfm_0+\frac{t}{T}\bfm_T+\frac{t}{T}\left(1-\frac{t}{T}\right)\mathrm{NNET}_\bfm(t).
\end{equation}
\paragraph{Covariance construction}
Let $f,g\colon(0,T)\to\bbR_{>0}$, and let $R_{xx},R_{xv},R_{vv}\colon(0,T)\to\bbR^{d\,\times\,d}$, where $R_{xx}$ and $R_{vv}$ are upper-triangular with strictly positive diagonal entries. On $(0,T)$, let 
\[
\Sigma_t\defeq R^\top_t\,R_t,
\]
where $R\colon(0,T)\to\bbR^{2d\times\,2d}$ is the Cholesky factor, and is given by
\[
R\defeq \begin{bmatrix}
    \sqrt{f}R_{xx}&\sqrt{f}R_{xv}\\
    \bbO_d&\sqrt{g}R_{vv}
\end{bmatrix}.
\]
We omit the subscript $t$ for simplicity. Block multiplication gives
\begin{equation}
    \Sigma = \begin{bmatrix}
        f\,R_{xx}^\top\,R_{xx}&f\,R_{xx}^\top\,R_{xv}\\
        f\,R_{xv}^\top\,R_{xx}&f\,R_{xv}^\top\,R_{xv}+g\,R_{vv}^\top\,R_{vv}
    \end{bmatrix}.
\end{equation}
Applying the product rule to $\Sigma_{xx}=f\,R_{xx}^\top\,R_{xx}$, the identity $\dot\Sigma_{xx}=\Sigma_{xv}+\Sigma_{vx}$ becomes
\begin{equation}
    \begin{aligned}
        \label{eq:kin_sig}
        \dot fR_{xx}^\top R_{xx}
        &=f\bigl[R_{xx}^\top(R_{xv}-\dot R_{xx})\\
        &\qquad +(R_{xv}-\dot R_{xx})^\top R_{xx}\bigr].
    \end{aligned}
\end{equation}
Let $\Omega\defeq R_{xv}-\dot R_{xx}-\frac{\dot f}{2f}R_{xx}$. Since $f>0$ on $(0,T)$, Equation~\ref{eq:kin_sig} becomes
\begin{equation*}
    R_{xx}^\top\Omega + \Omega^\top\,R_{xx} = 0 \text{ on }(0,T).
\end{equation*}
Equivalently,
\begin{equation}
    R_{xv} = \dot{R}_{xx} + \frac{\dot f}{2f}R_{xx} + R_{xx}^{-\top}K,\quad K^\top=-K,
\end{equation}
where $K:(0,T)\to\bbR^{d\times d}$.

There are two requirements left to be fulfilled:
\begin{itemize}
    \item Identity $\dot{\Sigma}_{xx}=\Sigma_{xv}+\Sigma_{vx}$ at $t=0$, and
    \item $\Sigma_t\to\bbO_{2d}$ when $t\to0^+$ and $t\to\,T^-$, which is to satisfy Constraint~\ref{eq:bound_constraint}.
\end{itemize}
The following lemma gives a sufficient condition to meet both requirements.
\begin{lem}
    \label{lem:sigma_goes_to_0_at_boundaries}
    Let $f,g\in C^1((0,T),\bbR_{>0})$, and let
    \begin{equation*}
        \begin{aligned}
            &R_{xx}\in C^2([0,T],\bbR^{d\times d}),\\
            &R_{vv}\in C^1([0,T],\bbR^{d\times d}),\\
            &R_{xv}=\dot{R}_{xx}+\frac{\dot f}{2f}R_{xx} \text{ on }(0,T).
        \end{aligned}
    \end{equation*}
    with $R_{xx},R_{vv}$ upper-triangular and having positive diagonal entries
    on $(0,T)$. Suppose that, at both endpoints,
    \[
        f\to0,\qquad \dot f\to0,\qquad
        \frac{\dot f^2}{f}\to0,\qquad g\to0.
    \]
    Then $\Sigma$ tends to $\bbO_{2d}$
    at both endpoints. Extending $\Sigma$ by zero there, its position block
    satisfies $\dot\Sigma_{xx}=\Sigma_{xv}+\Sigma_{vx}$ on $[0,T]$, with
    one-sided derivatives at $0$ and $T$.
\end{lem}
\paragraph{Choices of $f$ and $g$} 
We heuristically choose $f$ and $g$ by calibrating them to the force-free dynamics with two fixed endpoints.
\begin{equation*}
    \begin{aligned}
        &\df X_t = V_t \df t,\\
        &\df V_t = \sqrt{\lambda}M^{-1/2}\df W_t,\\
        &(X_0,V_0)=(x_0,v_0),\quad(X_T,V_T)=(x_T,v_T).
    \end{aligned}
\end{equation*}
This is a linear time-invariant SDE, which has an analytical solution~\citep[chap. 6]{sarkka2019applied}.
We solve this case analytically and obtain the covariance matrix at each time $t$.
We then choose $f,g$ so that our parameterization matches the ground-truth covariance in this case.
After calibration, our choice of $f,g$ is
\[
    g\colon[0,T]\to\bbR_{\geq0},\,g(t)=\frac{t(T-t)}{T},\,f(t)=g(t)^3.
\]
It is easy to check that this choice satisfies Lemma~\ref{lem:sigma_goes_to_0_at_boundaries}.

\section{Numerical Experiments}
\label{sec:experiments}
In all experiments using the proposed parameterization, we set \(B_{vv}\equiv\bbO_d\) and take \(R_{xx}\) and \(R_{vv}\) to be diagonal matrices with strictly positive diagonal entries for each Gaussian component. $R_{xx}, R_{vv}$ are the outputs of a neural network that satisfies Lemma~\ref{lem:sigma_goes_to_0_at_boundaries}.
We denote by BASE the parameterization given by~\ref{eq:du_para_mu_sig}, and PROPOSED the parameterization given in Section~\ref{sec:proposed_parameterization}.

Our comparison protocol is to take checkpoints of BASE and PROPOSED and compare their simulated paths.

Recall from Lemma~\ref{lem:log-likelihood}, path log-likelihoods under EU discretizations of~\ref{eq:uld} are $-\infty$ for BASE and finite for PROPOSED.

Following~\citet{du2024doob}, we report peak energies. Peak energy measures the maximum energy along a path, which is interpreted as the transition barrier. In general, more probable transition pathways cross lower transition barriers~\citep{du2024doob,tps-om,weinan2002string}.

\subsection{1-dimensional Double-Well potential}
The double-well potential has the form
\[
\calU(x) = \frac{(x^2-1)^2}{4},\quad\,x\in\bbR.
\]
We consider a unit-mass point. We set $(x_0,v_0)=(-1,0)$, $(x_T,v_T)=(1,0)$, $T=2$, $\lambda=\gamma=1$.
So our dynamics are given by
\[
\begin{aligned}
    \df X_t &= V_t\df\,t\\
    \df V_t &= (-X_t(X_t^2-1)-V_t)\df\,t+\df\,W_t.
\end{aligned}
\]

\begin{figure}
    \centering
    \includegraphics[width=0.9\linewidth]{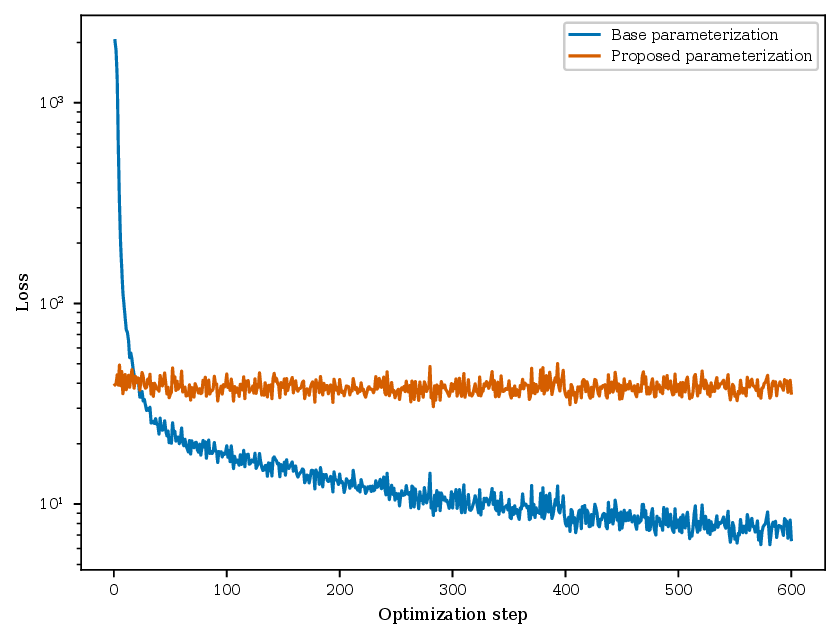}
    \caption{Loss curves for the 1d Double-Well potential}
    \label{fig:loss_curves_double_well}
\end{figure}

\begin{figure}
    \centering
    \includegraphics[width=0.9\linewidth]{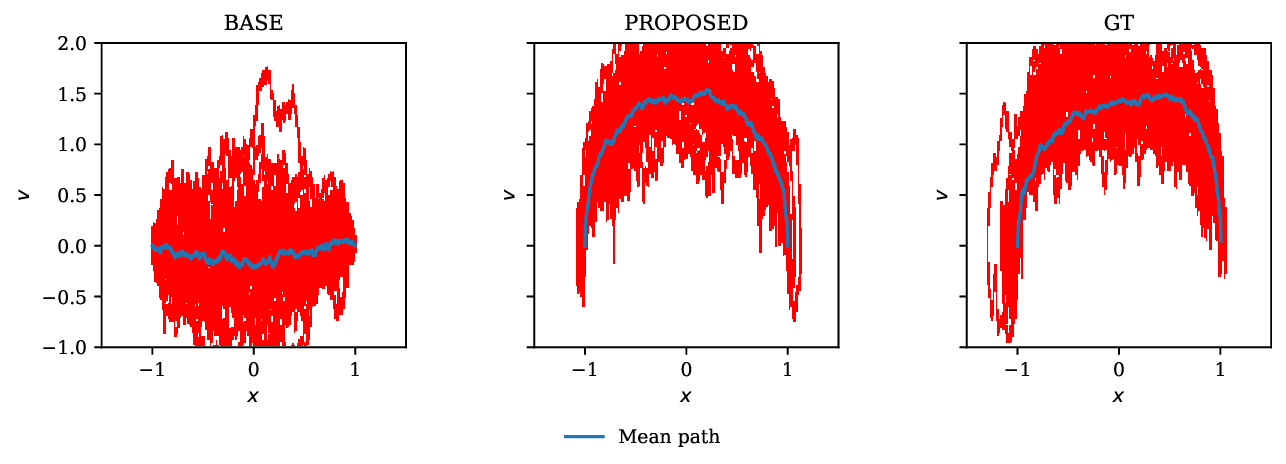}
    \caption{Three transition path ensembles: BASE, PROPOSED, and ground truth in the $1$-d double-well potential experiment}
    \label{fig:transition_paths_dw}
\end{figure}

To obtain the ground-truth path ensemble, we use a PDE solver to solve the Backward Kolmogorov equation for the Doob function $h$, and then use $h$ to simulate forward.
For both mean and covariance neural networks of Doob-Lagrangian variants, we use three width-128 Softplus layers with residual connections.
Figure~\ref{fig:loss_curves_double_well} shows loss curves during optimization of BASE and PROPOSED, and Figure~\ref{fig:transition_paths_dw} shows three path ensembles: those produced by BASE and PROPOSED, and the ground-truth one. The path ensemble produced by PROPOSED is closer to the ground truth than BASE's, even though BASE reaches a lower training loss.

\subsection{Muller-Brown potential}
The Muller-Brown potential has the form
\begin{equation*}
    \begin{aligned}
    \calU(x,y)&=\sum_{i=1}^4 A_i\exp\!\bigg(a_i(x-x_i)^2+\\&b_i(x-x_i)(y-y_i)+c_i(y-y_i)^2\bigg),
    \end{aligned}
\end{equation*}
$x,y\in\bbR$,
with
\[
\begin{array}{c|rrrr}
  i & 1 & 2 & 3 & 4\\ \hline
  A_i & -200 & -100 & -170 & 15\\
  a_i & -1 & -1 & -6.5 & 0.7\\
  b_i & 0 & 0 & 11 & 0.6\\
  c_i & -10 & -10 & -6.5 & 0.7\\
  x_i & 1 & 0 & -0.5 & -1\\
  y_i & 0 & 0.5 & 1.5 & 1
\end{array}
\]
We use unit masses, $T=2$, $\lambda=3$, and $\gamma=0.5$,
with endpoints
\[
    \begin{aligned}
        (x,y)_0&=A=(-0.5583,1.4417),\\
        (x,y)_T&=B=(0.6236,0.0280),\qquad v_0=v_T=(0,0).
    \end{aligned}
\]
We consider transition paths produced by fixed-length two-way shooting as ground truth. For this, MCMC accepts trajectories from a radius-$0.1$ position disk around $A$ to the same disk around $B$.

\begin{figure}
    \centering
    \includegraphics[width=\linewidth]{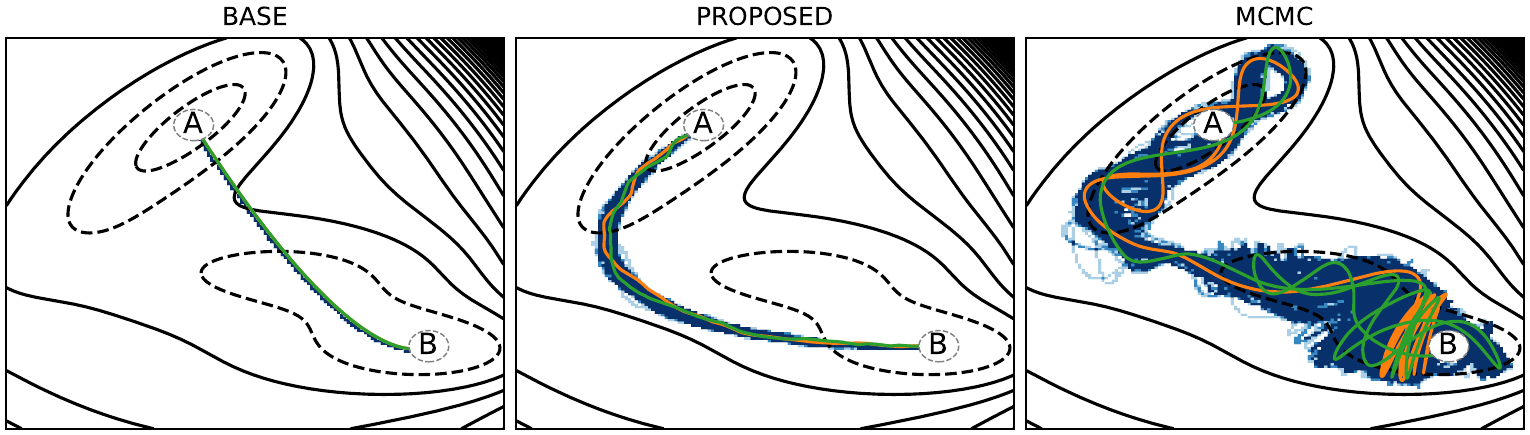}
    \caption{Three transition path ensembles: BASE, PROPOSED, and fixed-length two-way shooting with underdamped Langevin dynamics on Müller–Brown. Transition paths go from A to B.}
    \label{fig:transition_paths_mb}
\end{figure}

\begin{figure}
    \centering
    \includegraphics[width=\linewidth]{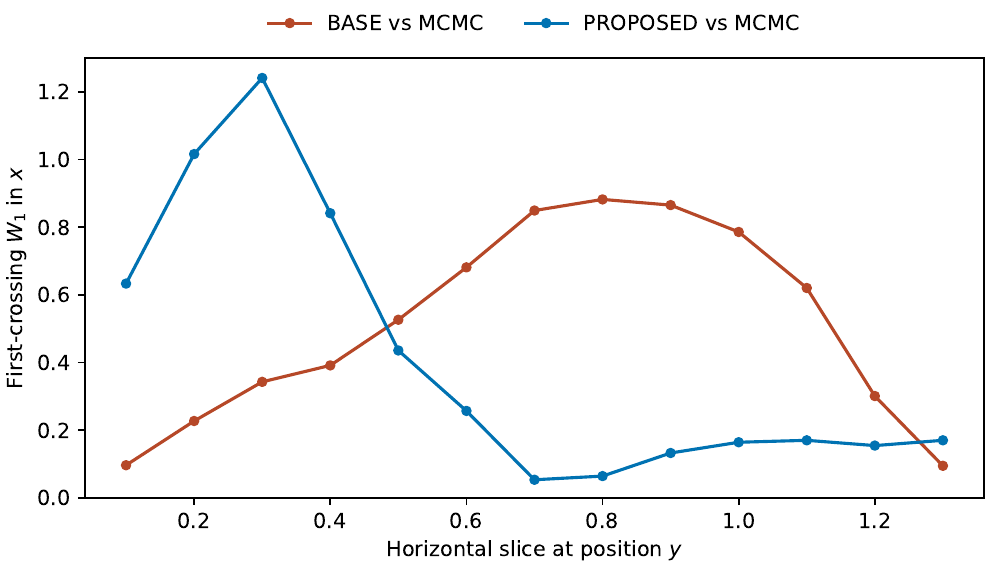}
    \caption{For each horizontal slice \(y\), we record the \(x\)-coordinate where each path first crosses downward. Then we compare those \(x\)-distributions of two Doob-Lagrangian variants with MCMC using \(W_1\) Wasserstein distance.}
    \label{fig:crossing_w1}
\end{figure}

We use a single-component model for both BASE and PROPOSED. Each uses $1.6$M force evaluations, while the figure for MCMC is $476.7$M. For both mean and covariance neural networks of Doob-Lagrangian variants, we use four width-128 Softplus layers with residual connections.
Figure~\ref{fig:transition_paths_mb} shows that PROPOSED follows the leftward bend visible in MCMC, while BASE takes a more direct route from $A$ to $B$.
We use the first-crossing Wasserstein distance to quantify route agreement between Doob-Lagrangian variants and MCMC. For each horizontal slice \(y\), we record the \(x\)-coordinate where each path first crosses downward. Then we compare those \(x\)-distributions with MCMC using \(W_1\).
Figure~\ref{fig:crossing_w1} shows that PROPOSED has lower first-crossing \(W_1\) at every plotted slice from \(y=0.5\) to \(1.2\), while BASE is closer on the four lowest slices near $B$.

We note that there may be differences between the qualitative results of BASE in Figure~\ref{fig:transition_paths_mb} and those in~\citep{du2024doob}, since the latter uses overdamped dynamics on Müller–Brown. 
\subsection{Molecular systems}
\label{sec:molecular_systems}
\paragraph{Experiment Setup} Our setup follows~\citep{du2024doob} and tests the Variational-Doob framework on the Alanine Dipeptide (ALDP) and Chignolin. ALDP consists of 22 atoms, and Chignolin consists of 10 residues (138 atoms). We use the AMBER14 ff14SB force field~\citep{maier2015ff14sb}, evaluated and differentiated with DMFF~\citep{wang2023dmff}. For mixtures, each Gaussian component receives a fixed share of the batch, and its average-over-samples loss is multiplied by its learned mixture weight.
We do not use internal coordinates (bond lengths and dihedral angles) for ALDP, as in~\citep{du2024doob}, since dynamics in internal coordinates do not follow~\ref{eq:uld}.
\paragraph{Alanine Dipeptide} We use the same five-layer, 256-wide residual Softplus backbone,
Adam optimizer with a learning rate of $10^{-4}$, and a batch size of 256 for both PROPOSED and BASE. Single-component models retain $38.4$M force evaluations
(150,000 updates); mixtures retain $51.2$M (200,000 updates). BASE uses an artificial positional diffusion of $10^{-4}$, and a soft endpoint standard deviation of $10^{-5}$.
\paragraph{Chignolin} We use five width-512 Swish layers without residual connections, following~\citep{du2024doob}'s released Chignolin config, an Adam optimizer with a $10^{-4}$ learning rate, and a batch size of 128. Single Gaussians are trained for 200,000 updates, while mixtures are trained for 400,000. The underdamped dynamics use physical atomic masses, a temperature of $300\,\mathrm{K}$, friction of $1\,\mathrm{ps}^{-1}$, a duration of $1\,\mathrm{ps}$, and training force-component clipping at $10^6$. The training budget was $25.6$M force evaluations per run with $K=1$ and $51.2$M per mixture run. Both the artificial positional diffusion parameter and the soft endpoint standard deviation of BASE set to $10^{-4}$.
\paragraph{Experimental Results} Tables~\ref{tab:alanine_dipeptide} and~\ref{tab:chignolin} show experimental results. We run different variants of the Variational-Doob framework: using either BASE or PROPOSED parameterization, and varying the number of components, $K$, of the Gaussian mixture. For each row, we conduct 5 independent seeded runs. Per seed, the path energy barrier is averaged over $1000$ paths. The row figure is the average and standard deviation of those 5 averages. Our PROPOSED parameterization outperforms the BASE one by a wide margin in all setups.
\begin{table}
\centering
\caption{Alanine Dipeptide experimental results}
\label{tab:alanine_dipeptide}
\small
\begin{tabular}{llrr}
\toprule
Method & $K$ & Mean $\overline E\pm$ seed SD \\
\midrule
BASE & 1 & $1148.47\pm644.59$ \\
PROP & 1 & $\mathbf{447.71}\pm368.12$ \\
\midrule
BASE & 2 & $893.23\pm343.32$ \\
PROP & 2 & $\mathbf{463.86}\pm249.76$ \\
\midrule
BASE & 5 & $586.57\pm140.68$ \\
PROP & 5 & $\mathbf{163.69}\pm244.86$ \\
\bottomrule
\end{tabular}
\end{table}

\begin{table}
\centering
\caption{Chignolin experimental results}
\label{tab:chignolin}
\small
\begin{tabular}{llrr}
\toprule
Method & $K$ & Mean $\overline E\pm$ seed SD \\
\midrule
BASE & 1 & $18268.32\pm8359.01$ \\
PROP & 1 & $\mathbf{11140.45}\pm5657.74$ \\
\midrule
BASE & 2 & $12925.24\pm9578.64$ \\
PROP & 2 & $\mathbf{9618.83}\pm3060.68$ \\
\midrule
BASE & 5 & $9751.12\pm2959.09$ \\
PROP & 5 & $\mathbf{6011.03}\pm1489.62$ \\
\bottomrule
\end{tabular}
\end{table}

\section{Related Work}
\label{sec:related_work}
\subsection{Different approaches to TPS}
There are two main branches of approaches to TPS, namely sampling and optimization. In the sampling branch, one runs a Markov-chain Monte Carlo (MCMC) typed algorithm on the path space until convergence to the distribution given by~\refeq{eq:TPS}. More specifically, the first step of the MCMC is to obtain an initial eligible path, for example, by running molecular dynamics on the~\refeq{eq:uld} for a long time. For each subsequent step, a new path is proposed from the current path by picking a point somewhere in the middle of the current path, then shooting backward to the initial state $z_0$ and forward to the target state $z_T$. A Metropolis-Hastings-like update rule is then used to determine whether the new path is accepted. We refer the reader to the surveys of~\citet{bolhuis2002transition,bolhuis2021transition}.\\
The Doob-Lagrangian framework belongs to the optimization branch. One sub-branch is to minimize a distance measure between the unconditioned reference distribution given by the~\refeq{eq:uld} and the conditioned distribution obtained by conditioning the ULD on the target state. For example, the Doob-Lagrangian can be viewed as minimizing the KL divergence~\citep[corollary 2, page 5]{du2024doob}. Another sub-branch is to minimize the negative logarithm of path densities~\citep{tps-om}. We note that~\citet{tps-om} assume the overdamped Langevin dynamics as the governing physics.
\section{Conclusion, Limitations and Future Work}
\label{sec:conclusion}
In this work, we propose a new parameterization to solve the variational problem in the Doob-Lagrangian framework that guarantees feasibility. Other benefits include eliminating the need to choose two hyperparameters: the covariance floor and the artificial spatial diffusion noise, and generalizing to Gaussian mixtures. Experiments clearly show improvements of the new parameterization. Our method might be improved by accommodating other coordinate systems, for example, internal coordinates in the form of bond lengths and dihedral angles.
\section*{Acknowledgement}
This research was supported in part from the Peter O’Donnell Foundation, the Jim Holland- Backcountry Foundation and in part from a grant from the Army Research Office accomplished under Cooperative Agreement Number W911NF-19-2-0333.
\bibliography{main}

@inproceedings{tps-om,
  title={Action-Minimization Meets Generative Modeling: Efficient Transition Path Sampling with the Onsager-Machlup Functional},
  author={Raja, Sanjeev and {\v{S}}{\'\i}pka, Martin and Psenka, Michael and Kreiman, Tobias and Pavelka, Michal and Krishnapriyan, Aditi S},
  booktitle={Proceedings of the 42nd International Conference on Machine Learning (ICML)},
  year={2025},
  organization={PMLR}
}

@inproceedings{du2024doob,
  author = {Du, Yuanqi and Plainer, Michael and Brekelmans, Rob and Duan, Chenru and No{\'e}, Frank and Gomes, Carla P. and Aspuru-Guzik, Al{\'a}n and Neklyudov, Kirill},
  title = {Doob’s Lagrangian: A Sample-Efficient Variational Approach to Transition Path Sampling},
  booktitle = {Advances in Neural Information Processing Systems},
  editor = {Globerson, A. and Mackey, L. and Belgrave, D. and Fan, A. and Paquet, U. and Tomczak, J. and Zhang, C.},
  pages = {65791--65822},
  publisher = {Curran Associates, Inc.},
  volume = {37},
  year = {2024}
}

@article{jing2022torsional,
      title={Torsional Diffusion for Molecular Conformer Generation}, 
      author={Bowen Jing and Gabriele Corso and Jeffrey Chang and Regina Barzilay and Tommi Jaakkola},
      journal={arXiv preprint arXiv:2206.01729},
      year={2022}
}

@book{sarkka2019applied,
  title={Applied stochastic differential equations},
  author={S{\"a}rkk{\"a}, Simo and Solin, Arno},
  volume={10},
  year={2019},
  publisher={Cambridge University Press}
}

@article{bolhuis2002transition,
  title={Transition path sampling: Throwing ropes over rough mountain passes, in the dark},
  author={Bolhuis, Peter G and Chandler, David and Dellago, Christoph and Geissler, Phillip L},
  journal={Annual review of physical chemistry},
  volume={53},
  number={1},
  pages={291--318},
  year={2002},
  publisher={Annual Reviews 4139 El Camino Way, PO Box 10139, Palo Alto, CA 94303-0139, USA}
}

@article{bolhuis2021transition,
  title={Transition path sampling as Markov chain Monte Carlo of trajectories: Recent algorithms, software, applications, and future outlook},
  author={Bolhuis, Peter G and Swenson, David WH},
  journal={Advanced Theory and Simulations},
  volume={4},
  number={4},
  pages={2000237},
  year={2021},
  publisher={Wiley Online Library}
}

@article{weinan2002string,
  title={String method for the study of rare events},
  author={Weinan, E and Ren, Weiqing and Vanden-Eijnden, Eric},
  journal={Physical Review B},
  volume={66},
  number={5},
  pages={052301},
  year={2002},
  publisher={APS}
}

@article{neumaier1997molecular,
  title={Molecular modeling of proteins and mathematical prediction of protein structure},
  author={Neumaier, Arnold},
  journal={SIAM review},
  volume={39},
  number={3},
  pages={407--460},
  year={1997},
  publisher={SIAM}
}

@article{maier2015ff14sb,
  title={ff14SB: improving the accuracy of protein side chain and backbone parameters from ff99SB},
  author={Maier, James A and Martinez, Carmenza and Kasavajhala, Koushik and Wickstrom, Lauren and Hauser, Kevin E and Simmerling, Carlos},
  journal={Journal of chemical theory and computation},
  volume={11},
  number={8},
  pages={3696},
  year={2015}
}

@article{wang2023dmff,
  title={Dmff: an open-source automatic differentiable platform for molecular force field development and molecular dynamics simulation},
  author={Wang, Xinyan and Li, Jichen and Yang, Lan and Chen, Feiyang and Wang, Yingze and Chang, Junhan and Chen, Junmin and Feng, Wei and Zhang, Linfeng and Yu, Kuang},
  journal={Journal of Chemical Theory and Computation},
  volume={19},
  number={17},
  pages={5897--5909},
  year={2023},
  publisher={ACS Publications}
}
\bibliographystyle{apalike}
\clearpage
\appendix
\thispagestyle{empty}

\onecolumn
\section{Missing proofs}
\label{sec:app_proof}
Theorem~\ref{thm:variational}.
    The pair $\left(\rho,r\right)$ is the unique minimizer of the Lagrangian action functional
    \begin{equation*}
    \calS(\Tilde{\rho},\Tilde{r})=\lambda\,\int_0^T\df\,t\int\df\,z\,\Tilde{r}(z,t)^\top\,M^{-1}\Tilde{r}(z,t)\Tilde{\rho}(z,t),
    \end{equation*}
    assuming $\calS(\rho,r)<\infty$,
    
    subject to
    \begin{align*}
        &\Tilde{\Tilde{b}}_x=v,\\
        &\partial_t\Tilde{\rho}=-\nabla_x\cdot\left(\Tilde{\Tilde{b}}_x\,\Tilde{\rho}\right)-\nabla_v\cdot\left(\Tilde{\Tilde{b}}_v\,\Tilde\rho\right)+\frac{\lambda}{2}\sum_{i=1}^d\frac{\partial_{v_i,v_i}\Tilde\rho}{m_i}\quad\forall\,0<t<T,\\
        &\Tilde\rho(z,0)=\delta(z-z_0),\quad\Tilde\rho(z,T)=\delta(z-z_T),\\
        &\Tilde{r}=\frac{M}{\lambda}\left(\Tilde{\Tilde{b}}_v-b_v\right).
    \end{align*}

\begin{proof}
    The proof is similar to the proofs of Corollary 1 and Theorem 1 of~\citep{du2024doob}, except that we replace $G=\frac{1}{2}\Xi\Xi^\top$ by $G=\frac{1}{2}\Xi_{vv}\Xi_{vv}^\top=\frac{\lambda\,M^{-1}}{2}$, and $\nabla_z$ by $\nabla_v$.
\end{proof}

Lemma~\ref{lem:log-likelihood}.
Fix the initial state $(x_0,v_0)$. Given an arbitrary small but fixed time step $\Delta_t$, suppose that we use the Euler-Maruyama (EU) algorithm to discretize the~\refeq{eq:uld} on the time grid $\{i\Delta_t\}_{i=0}^n$. Thus, the likelihood of any path $P=\{(x_0,v_0),(x_1,v_1),(x_2,v_2),\ldots,(x_n,v_n)\}$ under the discretization is \textbf{non-zero} \textit{if and only if} for all $0\leq\,i\leq\,n-1,x_{i+1}=x_i+v_i\Delta_t$. Provided the condition is satisfied, the path log-likelihood is given by
    \begin{equation*}
        \sum_{i=0}^{n-1}\left[\frac12\log\det(M)-\frac{d}{2}\log(2\pi\lambda\Delta_t)-\frac{\Delta_{v,i}^\top\,M\Delta_{v,i}}{2\lambda\Delta_t}\right]
    \end{equation*}
    where $\Delta_{v,i}=v_{i+1}-v_i-\Delta_t\,b_v(x_i,v_i)$ for all $0\leq\,i\leq\,n-1$.
\begin{proof}
The EM update is
\begin{equation}
  \begin{aligned}
    X_{i+1}
      &=X_i+V_i\Delta_t,\\
    V_{i+1}
      &=V_i+b_v(X_i,V_i)\Delta_t
        +\sqrt{\lambda \Delta_t}\,M^{-1/2}\xi_i,
  \end{aligned}
  \label{eq:target-em}
\end{equation}
where $\xi_0,\ldots,\xi_{n-1}\sim\calN(0,\bbI_d)$ are independent random vectors.\\
The likelihood of the path is given by~\citep[formula (5.45), page 68]{sarkka2019applied}
\begin{equation*}
    \begin{aligned}
    &\prod_{i=0}^{n-1}\rm{p}\left(X_{i+1},V_{i+1}\mid X_i,V_i\right)\\
    &=\prod_{i=0}^{n-1}\rm{p}\left(V_{i+1}\mid X_i,V_i\right)\times {\bm1}_{X_{i+1}=X_i+V_i\Delta_t}
    \end{aligned}
\end{equation*}
The conclusion follows from the fact that $(V_{i+1}\mid X_i,V_i) \sim\calN\left(V_i+b_v(X_i,V_i)\Delta_t,\lambda\Delta_t\,M^{-1}\right)$.
\end{proof}
Lemma~\ref{lem:w}.
    Given a candidate density $\Tilde{\rho}$ and one drift $\Tilde{\Tilde{b}}^{(0)}$ realizing $\Tilde{\rho}$, every drift realizing $\Tilde{\rho}$ is of the form
    \[
    \Tilde{\Tilde{b}}=\Tilde{\Tilde{b}}^{(0)}+w
    \]
    where $w\colon\bbR^{2d}\times(0,T)\to\bbR^{2d}$ satisfies the weighted divergence-free equation $\nabla\cdot(\Tilde{\rho}\,w)=0$ for all $z\in\bbR^{2d},\,t\in(0,T)$.
\begin{proof}
    Define the operator $\calA$ as
    \[
        \calA(\Tilde{\Tilde{b}},\Tilde{\rho})\defeq-\nabla_x\cdot\left(\Tilde{\Tilde{b}}_x\,\Tilde{\rho}\right)-\nabla_v\cdot\left(\Tilde{\Tilde{b}}_v\,\Tilde\rho\right)+\frac{\lambda}{2}\sum_{i=1}^d\frac{\partial_{v_i,v_i}\Tilde\rho}{m_i}.
    \]
    Thus,
    \[
        \calA(\Tilde{\Tilde{b}}^{(0)},\Tilde{\rho})=\partial_t\Tilde{\rho}.
    \]
    The conclusion follows from the fact that 
    \[
        \calA(\Tilde{\Tilde{b}},\Tilde{\rho}) = \calA(\Tilde{\Tilde{b}}^{(0)},\Tilde{\rho}) - \nabla\cdot\left(\Tilde{\rho}\left(\Tilde{\Tilde{b}}-\Tilde{\Tilde{b}}^{(0)}\right)\right).
    \]
\end{proof}
Lemma~\ref{lem:gau_div_free}. Let $g\colon\bbR^{n}\to(0,\infty),\quad g(z)=\calN(z\mid0,P)=\frac{\exp(-z^\top P^{-1}z/2)}{(2\pi)^d\det(P)^{1/2}}$ be a centered Gaussian density with covariance matrix $P$. Let $\beta\in\bbR^{n\times n}$ be a skew-symmetric matrix, i.e., $\beta=-\beta^\top$. Let $\omega\colon\bbR^{n}\to\bbR^{n},\quad\omega(z)=\beta\,P^{-1}z$. Then $\nabla\cdot(g\omega)=0.$
\begin{proof}
We have
\begin{equation}
    \begin{aligned}
    &\nabla\cdot\omega=\Tr(\beta\,P^{-1})=0,\\
    &\nabla\log\,g=-P^{-1}z,\\
    &\nabla\,g=g\nabla\log\,g=-g\,P^{-1}z.
    \end{aligned}
\end{equation}

Using the divergence product rule
\[
\nabla\cdot(g\omega) = (\nabla\,g)\cdot\omega+g(\nabla\cdot\omega) = (\nabla\,g)\cdot\omega = -g\,z^\top\,P^{-\top}\beta\,P^{-1}z = 0.
\]
where the final equality is due to the skew-symmetry of $\beta$.
\end{proof}
Lemma~\ref{lem:kin}.     Let $\Tilde{\Xi}_{xx},\Tilde{\Xi}_{xv},\Tilde{\Xi}_{vv}$ map $\bbR^{2d}\times[0,T]$ to $\bbR^{d\times\,d}$. Denote the matrix diffusion
    \[
    \Tilde{\Xi}\colon\bbR^{2d}\times[0,T]\to\bbR^{2d\times\,2d},\quad\Tilde{\Xi}(z,t)=\begin{bmatrix}
    \Tilde{\Xi}_{xx}(z,t)&\Tilde{\Xi}_{xv}(z,t)\\
    0_d&\Tilde{\Xi}_{vv}(z,t)
  \end{bmatrix}.
    \]
    Consider the SDE
\begin{equation}
  \df Z_t=\Tilde{\Tilde{b}}(Z_t,t)\df t+\Tilde{\Xi}(Z_t,t)\df\tilde{W}_t.
\end{equation}

For $0\leq\,s\leq\,t\leq\,T$, and $z\in\bbR^{2d}$, let 
\begin{equation}
    \begin{aligned}
        \mu_x(t,s,z)&=\bbE\,[X_t\mid\,Z_s=z],\\
        \mu_v(t,s,z)&=\bbE\,[V_t\mid\,Z_s=z],\\
        \Sigma_{xx}(t,s,z)&=\bbE[(X_t-\mu_x(t,s,z))(X_t-\mu_x(t,s,z))^\top\mid\,Z_s=z],\\
        \Sigma_{xv}(t,s,z)&=\mathbb E[(X_t-\mu_x(t,s,z))(V_t-\mu_v(t,s,z))^\top\mid\,Z_s=z],
    \end{aligned}
\end{equation}
and $\Sigma_{vx}(t,s,z)=\Sigma_{xv}^\top(t,s,z)$.

The following two statements are equivalent.
\begin{itemize}
    \item[1)]For $0\leq\,t<T,$\begin{equation}\label{eq:A}
        \Tilde{\Tilde{b}}_x(z,t)\equiv v,\quad
        \Tilde{\Xi}_{xx}\equiv\,\Tilde{\Xi}_{xv}\equiv0_d.
    \end{equation}
    \item[2)] For every $0\leq\,s<T$ and every deterministic state $Z_s=z$, the following moment identities hold for $s\leq t<T$,
    with right derivatives at $t=s$.
    
    \begin{equation}\label{eq:kin_raw}
        \frac{\partial\mu_x}{\partial\,t}(t,s,z) = \mu_v(t,s,z),\quad\frac{\partial\Sigma_{xx}}{\partial\,t}(t,s,z)=\Sigma_{xv}(t,s,z)+\Sigma_{vx}(t,s,z).
    \end{equation}
\end{itemize}
\begin{proof}
$1\Rightarrow2$: 
\[
\partial_t\mu_x(t,s,z)=\E\left[\Tilde{\Tilde{b}}_x(Z_t,t)\mid Z_s=z\right]=\E\left[V_t\mid Z_s=z\right]=\mu_v(t,s,z),
\]
where the first equality uses~\citep[5.50, p.70]{sarkka2019applied}, the second uses~\ref{eq:A}, and the third uses the definition of $\mu_v$.

\begin{align*}
\partial_t\Sigma_{xx}=&\E\left[\left(V_t - \mu_v\right)\left(X_t-\mu_x\right)^\top\mid Z_s=z\right] +\\ &\E\left[\left(X_t - \mu_x\right)\left(V_t-\mu_v\right)^\top\mid Z_s=z\right]\\
&=\Sigma_{xv}+\Sigma_{vx},
\end{align*}
where the first equality uses~\citep[5.53,p.70]{sarkka2019applied} and~\ref{eq:A}, and the second uses definitions.

$2\Rightarrow1$: Fix $z=(x,v)$ and $s<T$.
\[
\Tilde{\Tilde{b}}_x(z,s)=\E\left[\Tilde{\Tilde{b}}_x(Z_s,s)\right]=\partial_t\mu_x(s,s,z)=\mu_v(s,s,z)=v,
\]
where the first equality uses the deterministic state $Z_s=z$, the second uses~\citep[5.50,p.70]{sarkka2019applied}, the third uses statement 2), and the final uses the definition of $\mu_v$.

Using~\citep[5.53,p.70]{sarkka2019applied}, $\Tilde{\Tilde{b}}_x\equiv\,v$, and~\ref{eq:kin_raw}, we obtain
\[
\Tilde{\Xi}_{xx}(z,s)\Tilde{\Xi}_{xx}(z,s)^\top+\Tilde{\Xi}_{xv}(z,s)\Tilde{\Xi}_{xv}^\top(z,s) = \partial_t\Sigma(s,s,z) = 0
\]
Thus, taking trace on both sides
\[
\Tr(\Tilde{\Xi}_{xx}(z,s)\Tilde{\Xi}_{xx}(z,s)^\top)+\Tr(\Tilde{\Xi}_{xv}(z,s)\Tilde{\Xi}_{xv}^\top(z,s))=0
\]
However, $\Tr(\Tilde{\Xi}_{xx}(z,s)\Tilde{\Xi}_{xx}(z,s)^\top)$ and $\Tr(\Tilde{\Xi}_{xv}(z,s)\Tilde{\Xi}_{xv}^\top(z,s))$ are squared Frobenius norms of $\Tilde{\Xi}_{xx}(z,s)$ and $\Tilde{\Xi}_{xv}(z,s)$. Hence, both matrices are zero. 
\end{proof}
Lemma~\ref{lem:B_form}. Let $\mu_x,\mu_v$ map $[0,T]$ to $\bbR^d$, and $\Sigma_{xx},\Sigma_{xv},\Sigma_{vx},\Sigma_{vv}$ map $[0,T]$ to $\bbR^{d\times\,d}$ satisfy Identities~\refeq{eq:kin}. In addition, $\Sigma_{xx}(t),\Sigma_{vv}(t)$ are symmetric, and $\Sigma_{xv}(t)=\Sigma_{vx}^\top(t)$ for all $t$.\\
    Let $B_{xx},B_{xv}, B_{vx}$ map $[0,T]$ to $\bbR^{d\times\,d}$ as follows.
    \begin{equation}
      \begin{aligned}
        B_{xx}(t)&=\Sigma_{vx}(t)-\frac12\dot\Sigma_{xx}(t),\\
        B_{xv}(t)&=\Sigma_{vv}(t)-\frac12\dot\Sigma_{xv}(t),\\
        B_{vx}(t)&=-B_{xv}(t)^\top.
      \end{aligned}
    \end{equation}
    Let $B_{vv}\colon[0,T]\to\bbR^{d\times\,d}$ such that $B_{vv}(t)$ is skew-symmetric for all $t$.\\
    Then $B(t)$ is skew-symmetric for all $t$, where
    \begin{equation}
        B(t)=\begin{bmatrix}
            B_{xx}(t)&B_{xv}(t)\\B_{vx}(t)&B_{vv}(t)
        \end{bmatrix}.
    \end{equation}
\begin{proof}
    We only need to check that $B_{xx}$ is skew-symmetric. Indeed,
    \[
    B_{xx} = \Sigma_{vx} - \frac12\dot{\Sigma}_{xx} = \Sigma_{vx} - \frac12\left(\Sigma_{xv}+\Sigma_{vx}\right) = \frac12\left(\Sigma_{vx}-\Sigma_{vx}^\top\right).
    \]
\end{proof}
Theorem~\ref{thm:drift_construction}. Let $\Tilde{\rho}(\cdot,t)=\calN(\cdot\mid\mu_t,\Sigma_t)$ where $\mu,\Sigma$ satisfy Identities~\refeq{eq:kin}. 
    
    Let $\Tilde{\Tilde{b}}^{(0)}\colon\bbR^{2d}\times(0,T)\to\bbR^{2d}$ be $\Tilde{\Tilde{b}}^{(0)}(z,t)=\dot{\mu}_t+\frac12\left[\dot{\Sigma}_t-\Xi\Xi^\top\right]\Sigma_t^{-1}(z-\mu_t).$ 
    
    Let $B\colon[0,T]\to\bbR^{2d}$ be defined as in Lemma~\ref{lem:B_form}, and let $w\colon\bbR^{2d}\times(0,T)\to\bbR^{2d},\quad w(z,t)=B_t\Sigma^{-1}_t\left(z-\mu_t\right)$.

    Then, $\Tilde{\rho},\Tilde{\Tilde{b}}^{(0)},$ and $w$ satisfy Identities~\refeq{eq:nece_suff_w}. Thus, our drift construction is $\Tilde{\Tilde{b}}=\Tilde{\Tilde{b}}^{(0)}+w$.
\begin{proof}
    By Lemmas~\ref{lem:B_form} and~\ref{lem:gau_div_free}, we obtain $\nabla\cdot\left(\Tilde{\rho}\,w\right)=0$ for all $0<t<T$. Thus, it remains to check that $\Tilde{\Tilde{b}}^{(0)}_x + w_x \equiv v$ for all $t$.\\
    Let
    \[
        K=\frac12\left[\dot{\Sigma}-\Xi\Xi^\top\right].
    \]
    Thus, $K_{xx}=\frac12\dot\Sigma_{xx},K_{xv}=\frac12\dot\Sigma_{xv}$. Hence, $K_{xx}+B_{xx}=\Sigma_{vx}$ and $K_{xv}+B_{xv}=\Sigma_{vv}$.
    Thus,
    \[
    \begin{bmatrix}
        K_{xx}+B_{xx}&K_{xv}+B_{xv}
    \end{bmatrix}=\begin{bmatrix}
        \bbO_d&\bbI_d
    \end{bmatrix}\Sigma.
    \]
    Finally,
    \[
    \Tilde{\Tilde{b}}^{(0)}_x+w_x=\dot\mu_x+     \begin{bmatrix}
        K_{xx}+B_{xx}&K_{xv}+B_{xv}
    \end{bmatrix}\Sigma^{-1}(z-\mu)=\mu_v+\begin{bmatrix}
        \bbO_d&\bbI_d
    \end{bmatrix}(z-\mu)=\mu_v + v - \mu_v = v.
    \]
\end{proof}

Lemma~\ref{lem:sigma_goes_to_0_at_boundaries}.
    Let $f,g\in C^1((0,T),\bbR_{>0})$, and let
    \begin{equation*}
        \begin{aligned}
            &R_{xx}\in C^2([0,T],\bbR^{d\times d}),\\
            &R_{vv}\in C^1([0,T],\bbR^{d\times d}),\\
            &R_{xv}=\dot{R}_{xx}+\frac{\dot f}{2f}R_{xx} \text{ on }(0,T).
        \end{aligned}
    \end{equation*}
    with $R_{xx},R_{vv}$ upper-triangular and having positive diagonal entries
    on $(0,T)$. Suppose that, at both endpoints,
    \[
        f\to0,\qquad \dot f\to0,\qquad
        \frac{\dot f^2}{f}\to0,\qquad g\to0.
    \]
    Then $\Sigma$ tends to $\bbO_{2d}$
    at both endpoints. Extending $\Sigma$ by zero there, its position block
    satisfies $\dot\Sigma_{xx}=\Sigma_{xv}+\Sigma_{vx}$ on $[0,T]$, with
    one-sided derivatives at $0$ and $T$.
\begin{proof}
    We omit the subscript $t$ for simplicity of notation. All limits are taken with $t\to0^+$ and $t\to\,T^-$.
    
    We have that $\Sigma_{xx} = f\,R_{xx}^\top\,R_{xx} \to \bbO_d$. Furthermore, $\dot{\Sigma}_{xx} = \dot{f}\,R_{xx}^\top\,R_{xx} + f\left(R^\top_{xx}\dot{R}_{xx} + \dot{R}^\top_{xx}R_{xx}\right)\to\bbO_d$. 
    
    In addition,
    $f\,R_{xv}=f\dot{R}_{xx}+\frac{\dot{f}}{2}R_{xx}\to\bbO_d$, hence, $\Sigma_{xv},\Sigma_{vx}\to\bbO_d$. 
    
    Finally,
    \begin{equation}
        \begin{aligned}
            f\,R^\top_{xv}R_{xv} &= \left(\dot{R}^\top_{xx}+\frac{\dot{f}}{2f}R^\top_{xx}\right) \left(f\dot{R}_{xx}+\frac{\dot{f}}{2}R_{xx}\right) \\
            &= f\,\dot{R}^\top_{xx}\dot{R}_{xx} + \frac{\dot{f}}{2}\left(R^\top_{xx}\dot{R}_{xx} + \dot{R}^\top_{xx}R_{xx}\right) + \frac{\dot{f}^2}{4f}R^\top_{xx}R_{xx}
        \end{aligned}
    \end{equation}
    All addends in the second line go to $\bbO_d$ due to our hypotheses; hence, $f\,R^\top_{xv}R_{xv}\to\bbO_d$. Thus, $\Sigma_{vv}=f\,R^\top_{xv}R_{xv}+g\,R^\top_{vv}R_{vv}\to\bbO_d$.
    
    In conclusion, $\Sigma\to\bbO_{2d}$ and $\dot\Sigma_{xx}=\Sigma_{xv}+\Sigma_{vx}$ on $[0,T]$.
\end{proof}

\end{document}